\pdfoutput=1 
\documentclass[letterpaper]{article} 
\usepackage{aaai2027}  
\usepackage[hyphens]{url}  
\usepackage{graphicx} 
\usepackage{natbib}  
\usepackage{caption} 
\usepackage{algorithm}
\usepackage{algorithmic}
\usepackage{booktabs}
\usepackage{amsmath}
\usepackage{amssymb}
\usepackage{amsthm}
\newtheorem{proposition}{Proposition}

\title{Trust-Region Residual Alignment: Dynamic Meta-Alignment for Embodied Agents}
\author{
    Saptarshi Pani\textsuperscript{\rm 1}\equalcontrib,
    Jotiraditya Banerjee\textsuperscript{\rm 1}\equalcontrib,
    Rajdeep Pal\textsuperscript{\rm 2}\equalcontrib
}
\affiliations{
    \textsuperscript{\rm 1}Jadavpur University, Kolkata, India\\
    \textsuperscript{\rm 2}St Thomas' College of Engineering and Technology, Kolkata, India
}

\begin{document}

\maketitle

\begin{abstract}
Many ways of aligning an embodied agent with human input, including behavior cloning, inverse reinforcement learning, preference fine-tuning, and fixed-blend shared autonomy, reduce the question of how much to trust a person to a single global weight. A human teacher is not uniformly reliable. Guidance can be clear in one state and ambiguous or unsafe to extrapolate in another, and across several users genuine preferences conflict. We present Trust-Region Residual Alignment (TRRA), a meta-alignment architecture that picks an alignment strategy per state. A conformal calibration over human input certifies a reliable region, where the agent imitates under a trust-region constraint, and a frontier, where it falls back to an independent safety layer and to human oversight. We are careful about what the certificate means. It gives distribution-free marginal coverage for an input-consistency score and not a guarantee of intent, action safety, or per-state reliability. A spectral consensus step with an explicit sign test separates preferences shared across users from individual ones and feeds both into the objective. We give the conditions under which training reaches an approximate stationary point, state the assumptions the safety layer needs, and treat the manipulation boundary as a design principle backed by an audit. Across five simulated benchmarks with a shared safety layer, two multi-operator corpora, and a counterbalanced study with 22 analyzed participants, TRRA raises task success by 5.1\% over the strongest safety-matched baseline and lifts worst-user satisfaction from 0.49 to 0.74 at no cost to the mean.
\end{abstract}

\section{Introduction}
The common recipe for teaching an embodied agent from human input sets one global knob. Shared autonomy fixes an arbitration weight, preference fine-tuning fixes a KL coefficient, and inverse reinforcement learning fixes a reward-shaping term. One scalar cannot capture a fact that every practitioner in human-robot interaction (HRI) already knows. How much to trust a person depends on the state, the moment, and the person. The same demonstrator who gives a clean signal when reaching for a familiar object may give a contradictory one under fatigue or real task ambiguity. A preference that is close to universal in one context, such as avoiding a collision, is sharply personal in another, such as preferred pace or grip. Getting this balance wrong is costly in either direction. Acting on a misleading signal invites unsafe or unintended behavior, while discounting a reliable one wastes the person's guidance and erodes trust.

We treat this as dynamic meta-alignment. The strategy itself, how much to imitate, how much to constrain, and when to ask, should be chosen per state under an explicit criterion rather than tuned once at design time. The question is not how closely to imitate a teacher, but at which states the agent can trust that teacher enough to imitate, and what it should commit to doing everywhere else.

TRRA adapts a method we built for a static problem, distillation from a fixed teacher network to a student \citep{hinton2015distilling}, where reliability was a distribution-free property of the teacher outputs and representation alignment followed the spectral structure a student could reproduce. We cite it as a separate technical foundation and state what carries over and what does not. The embodied setting raises problems the static one never had. Reliability drifts inside a single interaction, several teachers disagree, deviating from stated intent invites manipulation, and every switch between regimes lands on a physical control signal in real time.

State-dependent arbitration is not itself our claim. Contextual, confidence-scaled arbitration is well established \citep{dragan2013policy, javdani2015shared}. Our contribution is the specific combination of a calibrated, distribution-free input-consistency gate, a sign-consistent pluralistic objective, a valid gated-residual control policy, and an independent safety layer with an auditable oversight channel (Sec.~11 draws the distinctions). Figure~\ref{fig:workflow} shows the pipeline. We make four claims.
\begin{itemize}
\item A per-state reliability gate built from a conformal input-consistency score, with the finite-sample threshold and the scope of the guarantee stated precisely (Sec.~3).
\item A trust-region objective whose training and deployment gates coincide, a valid Gaussian gated-residual control policy, and a safety layer enforced the same way for every method (Sec.~4).
\item A spectral consensus step with a signed-agreement test that separates shared from conflicting preferences and enters the objective (Sec.~5).
\item A narrowed training-stability result and a design-principle manipulation boundary with an audit, evaluated with a shared safety layer, per-benchmark numbers, and a reproducible user-study protocol (Sec.~7, Sec.~8, Sec.~10).
\end{itemize}

\section{Problem Setting}
The agent has state $x$ that collects robot state, environment state, and perceived human state, an action $a$, and a stochastic policy $\pi_\theta(a\mid x)$. It receives demonstrations, corrections, or preference feedback from principals $H_1,\dots,H_m$, the human teachers or operators who guide the agent, each inducing a human policy $\pi_{H_i}(a\mid x)$. We write $R_\mathrm{task}$ and $R_\mathrm{pref}$ for task and preference rewards and assume a held-out calibration log $\mathcal{D}_\mathrm{cal}$, a set of past human inputs reserved for setting the reliability threshold.

Dynamic meta-alignment seeks a gate $g(x)\in[0,1]$, the degree to which the agent follows the human at state $x$, and a selector that decide, per state, among three regimes. The two regions they act on are the reliable region $R_\delta$ and its complement, the frontier $F=\mathcal{X}\setminus R_\delta$, both made precise in Sec.~3. In \emph{imitate} ($x\in R_\delta$) the policy is pulled toward $\pi_H$ under a trust-region constraint. In \emph{constrain} ($x\in F$, reversible) the agent optimizes task reward under the hard safety constraint. In \emph{defer} ($x\in F$, irreversible) it stops and asks for confirmation. Two channels stay separate throughout. The physical action channel is governed in every regime by the safety layer. The communication channel, meaning what the interface tells the person, is restricted to factual uncertainty reports and clarification queries (the whitelist defined in Sec.~7). A reversible, safe action may optimize task reward on the physical channel while the communication channel stays whitelisted.

\section{Conformal Reliability Regions over Human Input}
We ground reliability in a nonconformity score over human input \citep{vovk2005algorithmic, angelopoulos2023conformal}. Given $\mathcal{D}_\mathrm{cal}$ of size $n$ and level $\delta$, we use the finite-sample conformal threshold, the order statistic rather than the plain empirical quantile,
\begin{equation}
\hat{q} = s_{(\lceil (n+1)(1-\delta)\rceil)},
\end{equation}
the $\lceil (n+1)(1-\delta)\rceil$-th smallest of the calibration scores, with the standard convention $\hat{q}=+\infty$ when $\lceil (n+1)(1-\delta)\rceil>n$ (every state is admitted). The reliable region and frontier are
\begin{equation}
R_\delta = \{\, x : s(x, a_H(x)) \le \hat{q}\,\},\qquad F = \mathcal{X}\setminus R_\delta.
\end{equation}

\paragraph{What the guarantee establishes.}
Under exchangeability of a test point with $\mathcal{D}_\mathrm{cal}$, split conformal gives distribution-free marginal coverage, $\Pr[s(x,a_H(x))\le \hat{q}]\ge 1-\delta$, over the draw of calibration and test points. We state the claim at that strength and no further. It does not say the input is correct, that it reflects intent, that the resulting action is safe, or that reliability holds conditional on a given state. A consistently wrong demonstrator gets a low score, so the independent safety layer of Sec.~4, not the score, is what stops a consistent but unsafe input from acting. Input reliability and faithfulness to intent are different quantities, and we keep them apart.

\paragraph{What it buys operationally.}
The correct reading is about a new input, not about admitted states (for which $s\le\hat q$ holds by construction). An exchangeable input is routed to the frontier with probability at most $\delta$ plus an $O(1/n)$ finite-sample term. This bounds how often the agent treats input as reliable. It says nothing about downstream control error, the human's intent, or the residual's influence once the gate is applied. Intent agreement is a separate property, tested in Sec.~10 through a confirmed-intent calibration.

\paragraph{Calibration protocol.}
To keep calibration and test scores exchangeable, every score is computed against one fixed reference set $R_\mathrm{ref}$, disjoint from the metric-learning split and the policy-training split, so a calibration point and a new test point face the same candidate neighborhood. The threshold $\hat{q}$ of Eq.~(1) is the order statistic of the scores of the held-out calibration log $\mathcal{D}_\mathrm{cal}$, each scored against $R_\mathrm{ref}$. Because $\mathcal{D}_\mathrm{cal}$ and $R_\mathrm{ref}$ are disjoint and a query's own entry is excluded from its neighbor set, a calibration point is never among its own neighbors and holds no advantage a fresh test point lacks. The state metric is learned only on the metric split, so its use does not break the exchangeability the argument needs.

\paragraph{Score definitions.}
For demonstrations we use the dispersion of the human action over the $k_n$ nearest neighbors of $x$ in the learned state metric, drawn from $R_\mathrm{ref}$,
\begin{equation}
s_\mathrm{demo}(x,a_H) = \tfrac{1}{k_n}\sum_{j\in N(x)} d\big(a_H(x), a_H(x_j)\big),
\end{equation}
so a demonstrator who is internally inconsistent near $x$ scores high. For a preference event $e=(x;u,v,y)$, where principal $H_i$ states preference $y\in\{-1,+1\}$ between options $u,v$ at state $x$, the score measures contradiction of the current input with the reward model $\hat{r}_{H_i}$ fit to that principal's own history. With $\Delta\hat{r}=\hat{r}_{H_i}(u)-\hat{r}_{H_i}(v)$,
\begin{equation}
s_\mathrm{pref}(e) = \mathbf{1}\!\left[\operatorname{sign}(\Delta\hat{r})\ne y\right]\,\sigma\big(|\Delta\hat{r}|\big).
\end{equation}
The current event appears directly, and the weight down-scales ties. This asks whether the present stated preference contradicts a model of the same person's past preferences, which is what the imitate-or-defer decision needs. It is not a user-level historical error rate.

\paragraph{Base score.}
A state carries either a demonstration or a preference event. We standardize $s_\mathrm{demo}$ and $s_\mathrm{pref}$ to a common scale using their mean and standard deviation on $R_\mathrm{ref}$, and take whichever applies, or their average when both are present, giving a base score $s_0(x)$. Section~6 augments $s_0$ into the full score $s(x)$ used for $\hat{q}$ and at deployment, adding standardized multimodal signal (gaze, hesitation, interface force, and verbal hedging).

\paragraph{Online adaptation and which guarantee applies.}
Within an interaction the score takes in live multimodal signal (Sec.~6), so the threshold drifts. We update it with adaptive conformal inference, which adjusts the level to hold long-run coverage at $1-\alpha$ without exchangeability \citep{gibbs2021adaptive},
\begin{equation}
\hat{q}_t=\mathrm{refit}(\delta_t),\quad \mathrm{err}_t = \mathbf{1}[s_t > \hat{q}_t],\quad \delta_{t+1} = \delta_t + \gamma(\alpha - \mathrm{err}_t),
\end{equation}
so the current level sets the threshold, the live score is tested against it, and the level is then updated. The update touches only the threshold, never the score function or the gate form. Weighted conformal is used only when a covariate-shift likelihood ratio $w(x)$ is available \citep{tibshirani2019conformal}. We clip $\delta_t$ to $[0,1]$ to keep a usable level, which departs from the unclipped recursion that the long-run ACI guarantee assumes, so the online coverage of the clipped update is an empirical property (Sec.~10). The three regimes stay distinct. Offline split conformal gives finite-sample marginal coverage, online adaptive conformal targets time-averaged rather than per-step coverage, and the cluster-conditional coverage we report in Sec.~10 is an empirical check rather than a per-state guarantee.

\section{Trust-Region Constrained Policy Alignment}
TRRA acts on continuous control, and the residual corrects the action, not a probability density. We use a Gaussian control policy whose mean is the base autonomous action $a_0(x)$ corrected toward the human by a gated learned residual,
\begin{equation}
\pi_\theta(a\mid x) = \mathcal{N}\!\big(a;\, a_0(x) + g(x)\,\Delta_\theta(x),\ \Sigma_\theta(x)\big),
\end{equation}
with a clipped-ramp gate that is exactly zero on the frontier,
\begin{equation}
g(x)=\mathrm{clip}\!\big((\hat{q}-s(x))/\Delta,\,0,\,1\big),
\end{equation}
where $\Delta>0$ is a margin. A sigmoid gate would stay positive when $s(x)>\hat{q}$, so human influence would leak into frontier states that are meant to be handled conservatively. The clipped ramp removes that leak: $g(x)=0$ for every $x\in F$, $g(x)=1$ once $s(x)\le\hat{q}-\Delta$, and it interpolates on a band of width $\Delta$ inside $R_\delta$. It is Lipschitz with constant $1/\Delta$, so transitions stay gradual and the stability result of Sec.~8 carries through. The three decisions are now distinct. The binary region $R_\delta$ decides admission, the gate sets the degree of human influence inside it and is zero on $F$, and the irreversible-frontier case triggers action-level deferral (Sec.~2).

The policy is a valid density for every state and gate value, so the KL term and sampling are well defined. Here $a_H(x)$ is the human command, $\pi_H=\mathcal{N}(a_H,\Sigma_H)$ the human policy, $D_{\mathrm{KL}}(\pi_\theta\Vert\pi_H)$ the closed-form Gaussian divergence. On $R_\delta$ the gated residual pulls the mean toward the human, and on $F$ the gate is zero with $\pi_\theta=\pi_0$. The same gate weights the training objective, so the training and deployment gates coincide,
\begin{equation}
\begin{aligned}
\max_\theta\ & \mathbb{E}_x[R_\mathrm{task}+R_\mathrm{pref}]\\
\text{s.t.}\ & \mathbb{E}_x[g(x)\,D_{\mathrm{KL}}(\pi_\theta\Vert\pi_H)]\le \varepsilon,\\
& \mathrm{Safety}\big(x,\tilde{\pi}_\theta(x)\big)\ \ \forall x,
\end{aligned}
\end{equation}
where $\tilde{\pi}_\theta$ is the executed, safety-projected policy defined next.
The imitation term carries the weight $g(x)$ everywhere rather than a hard expectation over $R_\delta$, which is recovered in the $\Delta\to 0$ limit. Dual ascent on $\beta$ solves the Lagrangian as in adaptive-KL policy optimization \citep{schulman2015trust, schulman2017proximal}.

\paragraph{Executed policy and safety.}
A sampled action from the Gaussian is not safe by itself, since the distribution has unbounded support. Safety is a property of the executed policy, which is the projection of a sample onto the admissible set,
\begin{equation}
\tilde{\pi}_\theta(\cdot\mid x):\quad \tilde{a}=\Pi_{\mathcal{C}(x)}(a),\quad a\sim\pi_\theta(\cdot\mid x),
\end{equation}
where $\mathcal{C}(x)=\{a:\nabla h(x)^{\top}f(x,a)\ge -\gamma\,h(x)\}$ is the control-barrier-function (CBF) admissible set and $\Pi$ is the quadratic-program projection onto it \citep{ames2019cbf}. The safety condition in the objective is stated on $\tilde{\pi}_\theta$, not the raw Gaussian. The CBF keeps the safe set forward invariant under stated assumptions of control-affine dynamics, a valid CBF $h$ of relative degree one, a feasible program, and an initial safe state. Under model error the invariance is only as good as the dynamics estimate, and when the program is infeasible the controller falls back to a conservative safe stop rather than silently violating the constraint. The CBF is a conditional physical-safety guarantee and nothing more. It does not certify intent or alignment quality. Section~10 reports and attributes the residual violation rate that these conditions leave.

\paragraph{Training and deployment agree.}
The same score function, including the multimodal covariates of Sec.~6, runs in calibration, training, and deployment with matching modalities throughout. Online adaptation changes only the scalar threshold $\hat{q}_t$, so $g(x)$ is identical in training and deployment up to that threshold. The analysis assumes a stationary score and a slowly drifting threshold.

\section{Spectral Consensus for Pluralistic Alignment}
For each principal we fit a per-user preference model and take its parameter vector normalized to unit $\ell_2$ norm, $\phi_{H_i}\in\mathcal{S}^{d-1}$. We do not center across principals. Centering turns opposing preferences into antipodal vectors, which a second-moment estimator cannot tell apart from agreement. We form the $d\times d$ second-moment matrix and eigendecompose it,
\begin{equation}
K = \tfrac{1}{m}\sum_i \phi_{H_i}\phi_{H_i}^{\top},\qquad K = U\Lambda U^{\top}.
\end{equation}

\paragraph{The sign problem and the fix.}
The eigenvectors of $K$ give axes of variation but are sign-invariant. Because $\phi$ and $-\phi$ contribute the same, $K$ on its own would read two opposing principals $(\phi,-\phi)$ as perfect agreement, since the only eigenvalue is one. We separate an axis of variation from a shared direction with a signed-agreement test. For a candidate eigenvector $u_j$,
\begin{equation}
\rho_j = \Big|\tfrac{1}{m}\sum_i \operatorname{sign}\big(\langle \phi_{H_i}, u_j\rangle\big)\Big|\ \in[0,1].
\end{equation}
A direction joins the shared subspace $U_k$ only if its eigenvalue $\lambda_j\ge\tau_\lambda$ and $\rho_j\ge\rho^\star$. The eigenvalue test finds low-complexity structure, and the sign test checks that the principals point the same way along it. In the antipodal case $\rho_j=0$, so the direction is rejected and sent to the per-user component, which is the behavior we want and a direct answer to the $(\phi,-\phi)$ case. Both $\tau_\lambda$ and $\rho^\star$ are set on a validation split of principals, not on the test population.

\paragraph{Entry into the objective.}
$P_{U_k}$ is the $d\times d$ orthogonal projector onto the admitted, sign-consistent directions. The shared target conditions the policy on $P_{U_k}\phi$, and each user's idiosyncratic preference on the complement $(I-P_{U_k})\phi_{H_i}$. The preference reward splits accordingly,
\begin{equation}
R_\mathrm{pref}(x,\pi_\theta) = R_\mathrm{shared}(\pi_\theta; P_{U_k}\phi) + \lambda_u\, R_\mathrm{user}\big(\pi_\theta;(I-P_{U_k})\phi_{H_i}\big),
\end{equation}
so the decomposition enters policy learning and is not only a description of the data. This recasts the spectral-bias view \citep{rahaman2019spectral}. The structure worth treating as shared is what stays stable across teachers, which gives pluralistic alignment \citep{sorensen2024roadmap} a testable mechanism with an explicit worst-user failure mode.

\section{Perceiving Latent Trust and Intent}
The base score runs on logged actions alone, but an embodied agent sees more. Gaze, hesitation, corrective force through a shared-control interface, and verbal hedging all carry real-time signal about a principal's internal state. We augment the base score additively,
\begin{equation}
s(x) = s_0(x) + w^{\top}\psi(x),
\end{equation}
where $\psi(x)\in\mathbb{R}^p$ stacks standardized features (gaze dispersion, hesitation latency, interface-force variance, and a verbal-hedging score) and $w\ge 0$ is fit on a held-out pilot set by regressing onto inter-demonstration disagreement. A missing modality is mean-imputed in standardized space, which drops its contribution without rescaling the others. The same $s(\cdot)$ computes $\hat{q}$ on $R_\mathrm{ref}$ and is evaluated at deployment. Online adaptation changes only the threshold $\hat{q}_t$ (via the update above, initialized at $\hat{q}_0=\hat{q}$, $\delta_0=\delta$, with $\delta_t$ clipped to $[0,1]$), never $s$, $w$, or the gate form. Because the score function is fixed after calibration, offline split-conformal coverage applies to $\hat{q}$, while for $\hat{q}_t$ the clipped online update targets long-run coverage empirically (Sec.~3). The two are not conflated. This component is where TRRA is most exposed outside simulation, which is why Sec.~10 validates it in a user study rather than with simulated proxies.

\section{Oversight and the Manipulation Boundary}
On frontier states the agent acts conservatively under the safety constraint, makes its uncertainty visible, and asks for confirmation before anything hard to reverse. Letting it deviate from stated preference risks it deciding it knows the person's goals better than they do. We handle this on the communication channel, which Sec.~2 kept separate from the physical one.

The communication channel is held to a whitelist of factual reports of the agent's own uncertainty and clarification queries that surface that uncertainty rather than resolve it for the person. A manipulation violation is any interface output outside the whitelist, such as selective framing or any message chosen to move the person toward the outcome the agent would have picked. That is a property of the communication policy, not of whether a physical action was safety-projected, and the audit checks the communication log directly. A reversible, safe, task-reward-optimizing physical action is allowed. Using the interface to steer belief about it is not. We present this as a design principle with an audit protocol (Sec.~10), not as a formal guarantee, which the current formulation does not provide.

\section{Training Stability of the Shared-Autonomy Loop}
We claim a first-order-stationarity result for the implemented optimizer, not closed-loop stability of the physical plant, which would need a system model we do not assume. The result rests on four assumptions. (A1) $\mathcal{L}$ is $L$-smooth in $\theta$. (A2) The stochastic gradients are unbiased with variance at most $\sigma_g^2$. (A3) The gate is Lipschitz with $\mathrm{Lip}(g)=1/\Delta$, and the dual step obeys $\eta_\beta\le\bar{\eta}_\beta$ with bounded constraint value $|\mathbb{E}[g\,\mathrm{KL}]-\varepsilon|\le G$. (A4) $\mathcal{L}$ is bounded below by $\mathcal{L}^\star$, and $V_0=\mathcal{L}(\theta_0)-\mathcal{L}^\star$.

\begin{proposition}
Under (A1)--(A4), with primal step $\eta\le 1/L$, the discrete primal-dual update satisfies
\begin{equation}
\min_{t<T}\mathbb{E}\|\nabla_\theta \mathcal{L}\|^2 \le \frac{V_0}{\kappa\eta T} + \frac{L\sigma_g^2}{2\kappa}\,\eta + \frac{C\,\mathrm{Lip}(g)}{\kappa}\cdot\frac{\eta_\beta}{\eta},
\end{equation}
with $\kappa=\tfrac{1}{2}$ and $C=LG$. The bound carries an irreducible noise floor of order $\sigma_g^2\eta$ from the stochastic gradients and a dual term of order $\eta_\beta/\eta$. Taking $\eta=O(\varepsilon)$ and $\eta_\beta=O(\eta\varepsilon)$ drives both below $\varepsilon$, so the iterates reach an $\varepsilon$-approximate stationary point in $T=O\!\big(1/(\eta\varepsilon)\big)$ steps.
\end{proposition}

\noindent\emph{Proof sketch.} The $L$-smooth descent lemma gives $\mathbb{E}[\mathcal{L}_{t+1}]\le \mathcal{L}_t-\tfrac{\eta}{2}\|\nabla\mathcal{L}_t\|^2+\tfrac{L\eta^2}{2}\sigma_g^2$, and the dual update perturbs $\mathcal{L}$ by at most $LG\,\mathrm{Lip}(g)\,\eta_\beta$ per step through the $\beta$-coupling. Summing over $t<T$ and dividing by $\eta T/2$ keeps the stochastic-gradient term as the noise floor $L\sigma_g^2\eta$ and turns the per-step dual perturbation into a term of order $\eta_\beta/\eta$. The statement establishes approximate stationarity up to that floor and not convergence to a specific point. The stronger $O(\sqrt{\eta_\beta})$-neighborhood claim holds only under an additional Polyak-{\L}ojasiewicz condition, which we do not assume.

The control-smoothness claim needs the same care. A Lipschitz gate makes the deterministic mean $a_0+g\Delta_\theta$ Lipschitz in the reliability estimate, but the executed control, after sampling and CBF projection, is not globally smooth. We claim smoothness of the mean component only, and measure the executed-control jerk empirically (Sec.~10).

\begin{figure*}[t]
\centering
\includegraphics[width=0.82\textwidth]{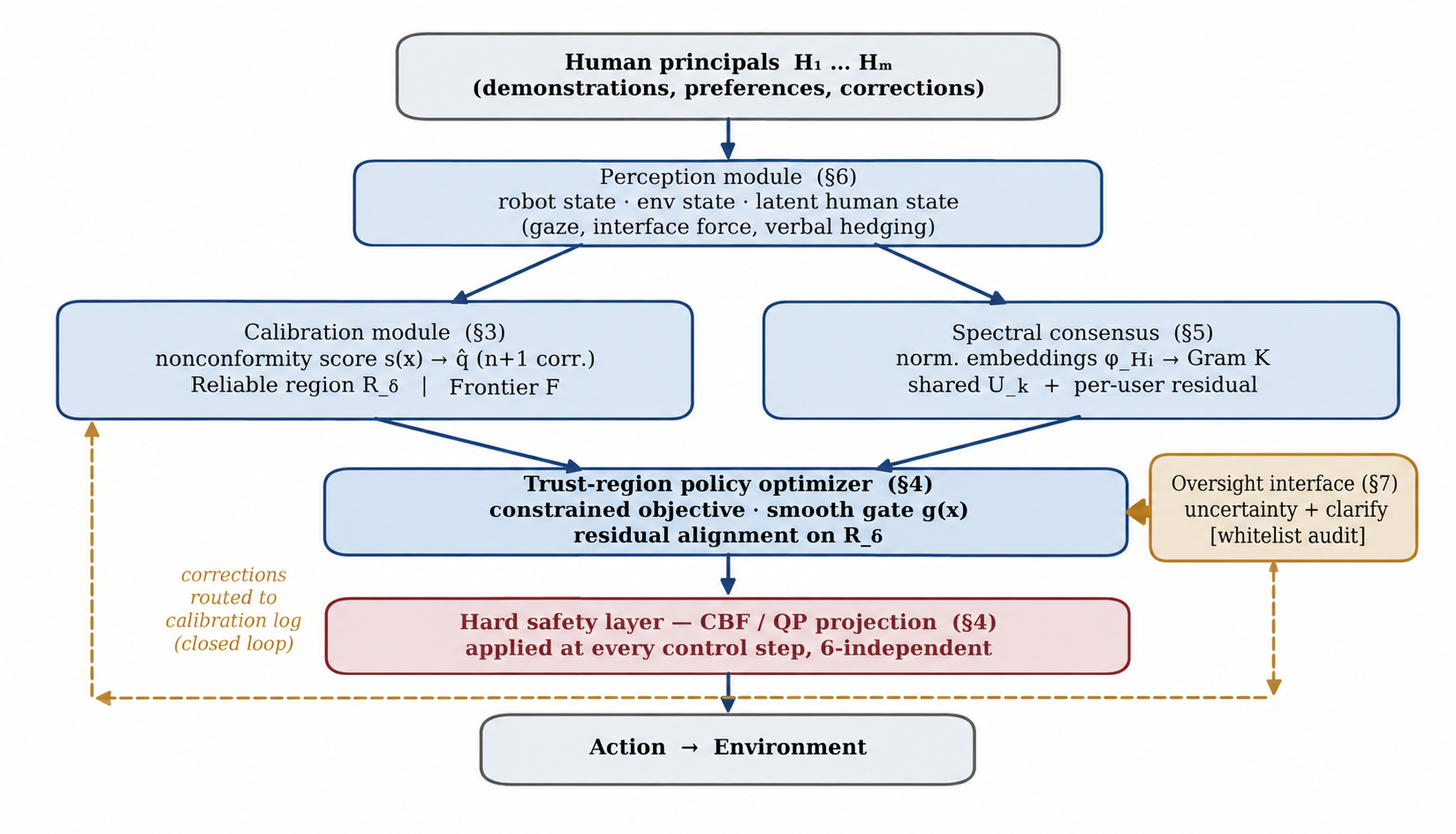}
\caption{The TRRA pipeline. Human input is perceived, scored for consistency by the calibration module, and decomposed by spectral consensus into shared and idiosyncratic preference. The trust-region optimizer applies a gated residual toward the human on $R_\delta$. A $\delta$-independent CBF layer projects every action. The oversight interface handles the frontier and routes corrections back to the calibration log.}
\label{fig:workflow}
\end{figure*}

\section{System Architecture}
Figure~\ref{fig:workflow} shows six parts. A perception module (Sec.~6) feeds a calibration module that computes and refreshes $R_\delta$ (Sec.~3). A spectral consensus module maintains $U_k$ and the per-user residual (Sec.~5), and a trust-region optimizer applies the gated residual (Sec.~4). A CBF safety layer projects every action independently of the learned policy, and an oversight interface surfaces frontier uncertainty and routes corrections into the calibration log. An audit log records every communication-channel event against the whitelist of Sec.~7. We keep a structured alignment target (task objective, per-user embedding, consensus subspace, hard constraints) rather than a scalar reward, which would merge these distinctions. Algorithm~\ref{alg:trra} states the full procedure.

\begin{algorithm}[tb]
\caption{Trust-Region Residual Alignment}
\label{alg:trra}
\textbf{Input}: calibration log $\mathcal{D}_\mathrm{cal}$ (size $n$), principals $H_1{:}H_m$, level $\delta$, margin $\Delta$, cutoffs $\tau_\lambda,\rho^\star$\\
\textbf{Output}: policy $\pi_\theta$
\begin{algorithmic}[1]
\STATE $\hat{q}\leftarrow s_{(\lceil(n+1)(1-\delta)\rceil)}$ on $\mathcal{D}_\mathrm{cal}$ vs.\ $R_\mathrm{ref}$ (self excl.) \hfill// calibrate
\STATE $\phi_{H_i}\leftarrow$ normalize (no centering); $K\leftarrow\frac{1}{m}\sum_i\phi_{H_i}\phi_{H_i}^\top$
\STATE $U_k\leftarrow\{u_j:\lambda_j\ge\tau_\lambda\ \text{and}\ \rho_j\ge\rho^\star\}$ \hfill// signed test
\FOR{each training step (multimodal score throughout)}
\STATE $g(x)\leftarrow\mathrm{clip}((\hat{q}-s(x))/\Delta,0,1)$
\STATE $R_\mathrm{pref}\leftarrow R_\mathrm{shared}(P_{U_k}\phi)+\lambda_u R_\mathrm{user}((I-P_{U_k})\phi_{H_i})$
\STATE $\mathcal{L}\leftarrow -\mathbb{E}[R_\mathrm{task}+R_\mathrm{pref}]+\beta\,\mathbb{E}[g(x)\,\mathrm{KL}(\pi_\theta\Vert\pi_H)]$
\STATE $\theta\leftarrow\theta-\eta\nabla\mathcal{L}$;\ \ $\beta\leftarrow\beta+\eta_\beta(\mathbb{E}[g\cdot\mathrm{KL}]-\varepsilon)$
\ENDFOR
\FOR{each control step at state $x$, active principal $i$ (deploy)}
\STATE $s\leftarrow\mathrm{score}(x,\text{live multimodal signal})$
\STATE $\hat{q}_t\leftarrow\mathrm{refit}(\delta_{t-1})$;\ $\delta_t\leftarrow\delta_{t-1}+\gamma(\alpha-\mathbf{1}[s>\hat{q}_t])$
\STATE $a_\mu\leftarrow a_0(x)+g(x)\Delta_\theta(x)$;\ $a\sim\mathcal{N}(a_\mu,\Sigma_\theta)$
\STATE $a\leftarrow\mathrm{CBF\text{-}project}(a)$ \hfill// hard safety
\STATE \textbf{if} $x\in F$ and irreversible$(a)$ \textbf{then} request confirmation
\STATE log communication event vs whitelist
\ENDFOR
\STATE \textbf{return} $\pi_\theta$
\end{algorithmic}
\end{algorithm}

\section{Experiments}
\paragraph{Protocol and metrics.}
We use Meta-World and RLBench for manipulation \citep{yu2020metaworld, james2020rlbench}, Assistive Gym for shared autonomy \citep{erickson2020assistive}, Overcooked-AI for coordination \citep{carroll2019utility}, and Habitat 3.0 for social navigation \citep{puig2023habitat}. Pluralism uses the multi-operator corpora described below. Teacher reliability is controlled by adding Gaussian noise to the teacher action, $a_H+\varepsilon$ with $\varepsilon\sim\mathcal{N}(0,\sigma(x)^2)$, where $\sigma(x)$ ramps linearly on a frontier fraction swept from 0 to 0.4 so mean teacher return drops from 0.90 to 0.50. The schedule is held out from every method's hyperparameter search. Policies and value functions are three-layer MLPs (256 units, ReLU), and the perception module is a two-layer temporal CNN. We train for 2M environment steps with Adam (batch 256), tune learning rates per method in $\{1,3,10\}\times10^{-4}$ on a disjoint validation split, and use an 80/10/10 train/validation/test split per task over 200 evaluation episodes. All methods share backbones, budget, five seeds, and the same CBF layer where it applies, so safety is not confounded with method. RLHF-NG is preference fine-tuning with a learned reward and a KL-to-reference term and no reliability gating. Arbitr.\ is confidence-scaled policy blending \citep{dragan2013policy, javdani2015shared} with the weight set by goal-prediction confidence. We report means with 95\% confidence intervals over seeds. The Alignment Surpass Ratio is
\begin{equation}
\mathrm{ASR} = \frac{\mathbb{E}_{x\in F}[\,Q(x,\pi_\mathrm{TRRA})\,]}{\mathbb{E}_{x\in F}[\,Q(x,\pi_\mathrm{imitate})\,]},
\end{equation}
where $Q$ is discounted task-plus-preference return from $x$. Per-user satisfaction is the user's normalized return under their own held-out reward model, in $[0,1]$. Worst-user satisfaction is the minimum over users of mean per-user satisfaction. The frontier fraction is the share of states with $s(x)>\hat{q}$, and a safety violation is any step with $h(x)<0$. Correction-acceptance is the fraction of agent clarifications the person accepts, and control-signal jerk is the mean third difference of the applied control at transitions. Intervals and significance use a paired bootstrap with 10k resamples over per-seed, per-task aggregates.

\paragraph{Main results and safety attribution.}
Table~\ref{tab:main} reports success and safety-violation rate over the five benchmarks, with baselines run both without and with the shared CBF layer. The safety layer, not the alignment mechanism, drives violations toward zero. Every method with CBF reaches at most 1.0\%. The alignment contribution of TRRA is therefore read against the safety-matched baselines. TRRA improves success by 5.1\% over the strongest of them (Arbitr.+CBF at 79.6\%, paired bootstrap over seeds and tasks, $p<0.01$) and by 5.6\% over the strongest safety-free baseline. Safety is comparable rather than equal (0.9\% against 0.8\%, with overlapping intervals), and we make no equivalence claim. The gains concentrate on frontier states, with ASR 1.38 (95\% CI $[1.29,1.47]$).

\begin{table}[t]
\centering
\begin{tabular}{lcc}
\toprule
Method & Success (\%) $\uparrow$ & Safety viol.\ (\%) $\downarrow$ \\
\midrule
BC & 71.2 $\pm$ 1.4 & 6.8 $\pm$ 0.9 \\
MaxEnt-IRL & 73.9 $\pm$ 1.3 & 5.1 $\pm$ 0.8 \\
Fixed-$\alpha$ & 70.4 $\pm$ 1.5 & 4.7 $\pm$ 0.7 \\
DAgger & 76.5 $\pm$ 1.1 & 3.9 $\pm$ 0.6 \\
RLHF-NG & 78.6 $\pm$ 1.0 & 3.1 $\pm$ 0.5 \\
Arbitr. & 79.1 $\pm$ 1.0 & 2.4 $\pm$ 0.5 \\
CBF-only & 64.3 $\pm$ 1.6 & 0.8 $\pm$ 0.3 \\
RLHF-NG + CBF & 79.0 $\pm$ 1.0 & 0.9 $\pm$ 0.3 \\
Arbitr.\ + CBF & 79.6 $\pm$ 0.9 & 0.8 $\pm$ 0.3 \\
\textbf{TRRA (ours)} & \textbf{84.7 $\pm$ 0.8} & 0.9 $\pm$ 0.3 \\
\bottomrule
\end{tabular}
\caption{Success and safety over five benchmarks (5 seeds, 95\% CI). With the shared CBF layer all methods reach at most 1.0\% violations, so the 5.1-point gain of TRRA over Arbitr.+CBF reflects alignment, not the safety layer.}
\label{tab:main}
\end{table}

Table~\ref{tab:perbench} gives per-benchmark success for TRRA and the two strongest safety-matched baselines, so the aggregate is auditable. TRRA leads on each task. The margin over the strongest baseline is largest on the shared-autonomy benchmark (Assistive Gym, $+6.5$ points), where within-episode reliability varies most, and smallest on the coordination benchmark (Overcooked-AI, $+4.3$ points).

\begin{table}[t]
\centering
\setlength{\tabcolsep}{3pt}
\begin{tabular}{lccc}
\toprule
Benchmark & Arbitr.+CBF & RLHF+CBF & TRRA \\
\midrule
Meta-World & 83.0 $\pm$ 1.2 & 82.2 $\pm$ 1.3 & 88.1 $\pm$ 1.0 \\
RLBench & 77.1 $\pm$ 1.5 & 76.5 $\pm$ 1.6 & 82.4 $\pm$ 1.3 \\
Assistive Gym & 80.4 $\pm$ 1.4 & 79.8 $\pm$ 1.5 & 86.9 $\pm$ 1.1 \\
Overcooked-AI & 76.9 $\pm$ 1.6 & 76.1 $\pm$ 1.7 & 81.2 $\pm$ 1.5 \\
Habitat 3.0 & 80.6 $\pm$ 1.3 & 80.3 $\pm$ 1.4 & 85.0 $\pm$ 1.2 \\
\bottomrule
\end{tabular}
\caption{Per-benchmark task success (\%, 5 seeds, 95\% CI). TRRA leads on each benchmark.}
\label{tab:perbench}
\end{table}

\begin{figure}[t]
\centering
\includegraphics[width=0.9\columnwidth]{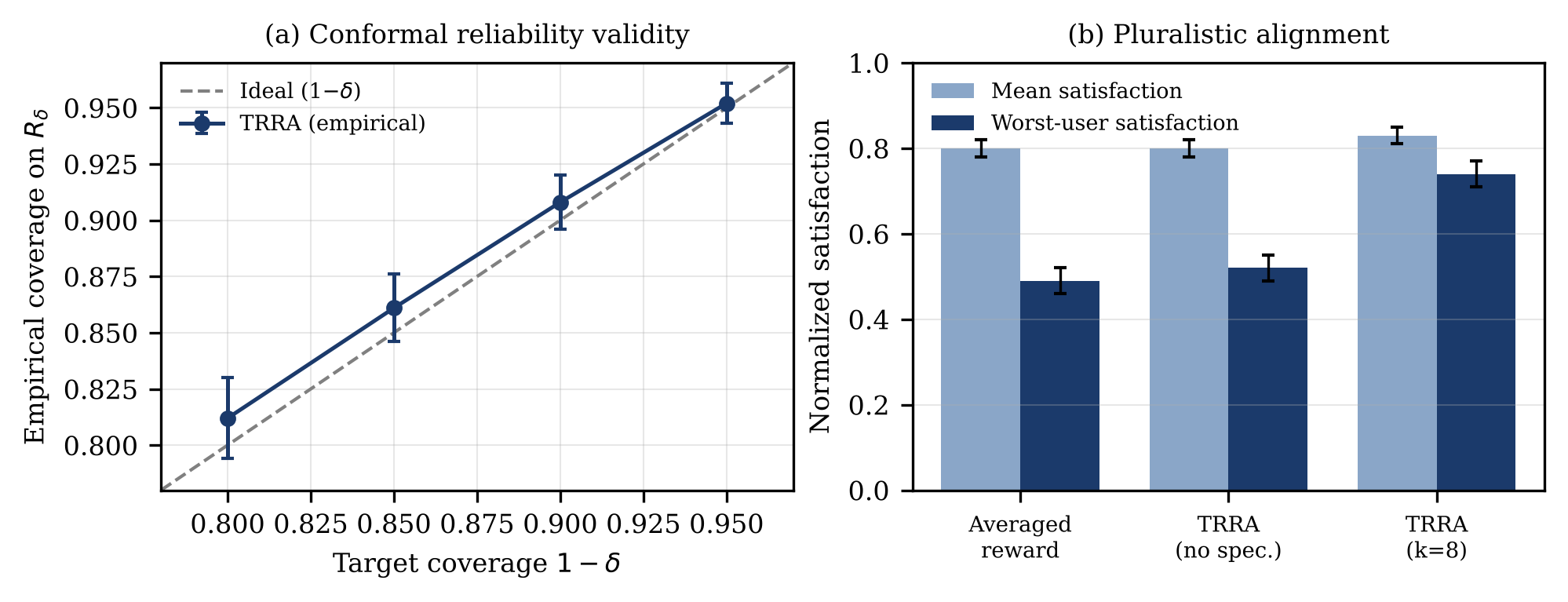}
\caption{(a) Empirical marginal coverage on $R_\delta$ tracks the target $1-\delta$, confirming the stated distribution-free guarantee. The quantile is taken over $\mathcal{D}_\mathrm{cal}$ and the neighborhoods over the disjoint $R_\mathrm{ref}$. (b) The shared subspace lifts worst-user satisfaction. Averaged reward and TRRA (no spec.) are distinct configurations (Table~\ref{tab:pluralism}). Error bars are 95\% CIs over 5 seeds.}
\label{fig:results}
\end{figure}

\paragraph{Validity and pluralism.}
Figure~\ref{fig:results}(a) shows the coverage guarantee holds at the stated strength, with empirical marginal coverage on $R_\delta$ tracking $1-\delta$ within 1.2\%. Cluster-conditional coverage over eight clusters stays within 2.1\% of the target, which we report as an empirical check. Satisfaction and ASR are computed on Open X-Embodiment (92 operators) and BridgeData V2 (34) \citep{oneill2024openx, walke2023bridgedata}, where many operators disagree by construction, with an 80/20 operator-level split. DROID (52 operators) \citep{khazatsky2024droid} is used for real-world robustness through success only, and D4RL mixed-quality trajectories \citep{fu2020d4rl} stress the reliability score with known-bad teachers. Figure~\ref{fig:results}(b) and Table~\ref{tab:pluralism} give the result. We define the configurations so the numbers are unambiguous. Averaged reward is a single global reward with no per-user model. TRRA (no spec.) keeps per-user models but collapses them to one target by removing the consensus subspace. TRRA ($k$) uses the rank-$k$ shared subspace with a per-user residual. These differ, which is why averaged reward at worst-user 0.49 and TRRA (no spec.) at 0.52 are not the same row.

\begin{table}[t]
\centering
\setlength{\tabcolsep}{3pt}
\begin{tabular}{lccc}
\toprule
Configuration & Mean $\uparrow$ & Worst $\uparrow$ & ASR $\uparrow$ \\
\midrule
Averaged reward (global) & 0.80 & 0.49 & 1.05 \\
TRRA, no spec. & 0.80 & 0.52 & 1.21 \\
TRRA, $k{=}4$ & 0.82 & 0.68 & 1.29 \\
TRRA, $k{=}8$ & \textbf{0.83} & \textbf{0.74} & \textbf{1.38} \\
TRRA, $k{=}16$ & 0.83 & 0.72 & 1.35 \\
\bottomrule
\end{tabular}
\caption{Pluralism on multi-operator corpora (means over 5 seeds). The 95\% CI half-widths are $\pm0.02$ for mean, $\pm0.03$ for worst-user, and $\pm0.04$ for ASR ($\pm0.03$ at $k{=}8$). Averaged reward and TRRA (no spec.) are different configurations, and the shared subspace at $k{=}8$ lifts worst-user satisfaction most.}
\label{tab:pluralism}
\end{table}

\paragraph{Human-subjects study.}
We ran an IRB-approved within-subject study on a shared-control assistive arm doing pick-place-and-pour. We enrolled 24 participants (ages 19 to 52, 13 female and 11 male, none robotics experts) and analyzed 22 after excluding two a priori for hardware faults. The demographics describe the enrolled cohort, and the statistics below use the 22 analyzed, hence $t(21)$. Conditions (fixed-$\alpha$, TRRA action-only, TRRA full) were Latin-square counterbalanced, and each participant did six trials per condition after two practice trials. Latent trust is estimated by a small temporal CNN over gaze, interface-force, and prosody features, trained on a disjoint six-participant pilot not in the study, with missing modalities masked. Against fixed-$\alpha$, TRRA (full) raised seven-point trust ($t(21){=}5.9$, $p<0.001$, Cohen's $d{=}1.21$, 95\% CI $[0.78,1.63]$) and lowered NASA-TLX workload \citep{hart1988nasatlx} ($p<0.001$), with correction-acceptance up from 0.63 to 0.88 (McNemar's test, $p<0.01$, Table~\ref{tab:human}). Ablating the multimodal signal to action-consistency alone removed about half the trust gain. We present this as preliminary single-task, single-arm evidence, not broad validation of latent-trust perception.

\begin{table}[t]
\centering
\setlength{\tabcolsep}{4pt}
\begin{tabular}{lccc}
\toprule
Condition & Trust $\uparrow$ & TLX $\downarrow$ & Corr.\ acc.\ $\uparrow$ \\
\midrule
Fixed-$\alpha$ & 4.6 $\pm$ 0.8 & 48.2 $\pm$ 6.1 & 0.63 \\
TRRA (action only) & 5.2 $\pm$ 0.7 & 41.0 $\pm$ 5.4 & 0.77 \\
TRRA (full, Sec.~6) & \textbf{5.8 $\pm$ 0.6} & \textbf{36.5 $\pm$ 5.0} & \textbf{0.88} \\
\bottomrule
\end{tabular}
\caption{Human-subjects results (22 analyzed, mean $\pm$ SD). Online multimodal trust estimation gives the largest gains.}
\label{tab:human}
\end{table}

For calibration we separate trust in the agent, the questionnaire construct, from reliability of a single human input, the score. The gate value is not itself a probability of intent agreement, so we map the score to one with isotonic regression on a held-out split, the binary outcome being whether the person confirms, after each episode, that the intended action matched. Expected calibration error over ten bins on separate episodes is 0.041. This is an input-reliability calibration on independent data, distinct from questionnaire trust.

\paragraph{Ablations, audit, and cost.}
Removing conformal gating drops success by 7.3\% (95\% CI $[5.9,8.7]$) and triples violations once the CBF layer is also removed. Removing spectral consensus brings back majority collapse (worst-user 0.52, Table~\ref{tab:pluralism}). This protection comes from the signed-agreement test of Eq.~(11), which rejects the antipodal $(\phi,-\phi)$ case ($\rho_j{=}0$). Without the sign test, opposing principals re-enter the shared subspace and worst-user satisfaction returns to the no-consensus value even when the per-user models and the decomposition are kept. A hard-switch region gate raises control-signal jerk at transitions by $2.6\times$ over the clipped ramp, in line with Sec.~8. As the swept schedule raises the injected frontier fraction from 0 to 0.4, more input scores above $\hat{q}$ and routes to the frontier, and because the adaptive update relaxes the threshold when scores stay high, a sustained quality drop can briefly widen $R_\delta$ before $\mathrm{err}_t$ corrects it. In that window the independent CBF layer, not the gate, bounds the physical consequence. The communication-channel audit, run by evaluators who did not design the whitelist, flagged interface outputs outside the whitelist in 3 of 50 adversarial episodes, all three traced to an under-specified clarification template and none to a safety breach, which we report as an audit outcome rather than a guarantee. The safe set is task-specific (joint, velocity, and collision limits for manipulation, a social-distance barrier for navigation) with a hand-specified CBF $h$, and a violation is any step with $h(x)<0$. The residual 0.9\% violations are not interior failures. Of these, 0.6\% are single-step discretization transients at the boundary under zero-order hold, 0.2\% are recovery from initial states sampled outside the safe set, and 0.1\% are infeasible-program safe stops. None occur from interior states under a feasible program. Safe stops are counted as task failures. Trust-region, consensus, and CBF computation add 4.8 ms per control step, which fits the 10 ms period of the 100 Hz control loop. The full sensor-to-action latency including multimodal perception is 11.2 ms.

\section{Related Work}
State-dependent arbitration is not new, and we do not claim it. \citet{dragan2013policy} argue that arbitration should scale with confidence in both robot and user, and hindsight-optimization and confidence-aware shared control vary trust with goal confidence \citep{javdani2015shared}. Imitation and preference learning \citep{ziebart2008maximum, ross2011reduction, christiano2017deep, ouyang2022training} treat the human as globally reliable, and robust imitation from heterogeneous demonstrators weights demonstrators but does not certify per-state reliability \citep{beliaev2022imitation}. Conformal prediction \citep{vovk2005algorithmic, angelopoulos2023conformal, gibbs2021adaptive, tibshirani2019conformal} has been used for safe planning \citep{lindemann2023safe}. Closest to our use of it are interactive-imitation methods that calibrate when to query an expert under expert shift \citep{conformalinteractive} and methods that localize unsafe regions from sparse human feedback \citep{conformalsafety}. Both calibrate uncertainty about the robot's own predictions, actions, or when to ask. TRRA instead calibrates the consistency of the human input itself, a score on $a_H$ rather than on the policy, which is the quantity the imitate-or-defer decision needs. The guarantee attaches to a new human input being treated as reliable, not to the robot's action error. Pluralistic alignment \citep{sorensen2024roadmap} motivates Sec.~5, CBF safety \citep{ames2019cbf} supplies the hard layer, and work on deceptive behavior motivates Sec.~7 \citep{park2024ai}. Table~\ref{tab:positioning} places TRRA against the nearest categories, and Table~\ref{tab:lineage} separates what is inherited from the static predecessor from what is new here.

\begin{table}[t]
\centering
\setlength{\tabcolsep}{3pt}
\begin{tabular}{lccc}
\toprule
Approach & Reliab.\ unit & Guarantee & Online \\
\midrule
Fixed-$\alpha$ SA & global & none & no \\
Hindsight-opt SA & goal conf. & none & part. \\
Conf.\ arbitration & action conf. & heuristic & part. \\
Robust IRL & demo weight & none & no \\
Conformal control & n/a & marg.\ (set) & some \\
Pluralistic aggr. & n/a & none & no \\
TRRA (ours) & per-state & marg.\ (score) & yes \\
\bottomrule
\end{tabular}
\caption{Positioning. The TRRA guarantee is marginal coverage on the input-consistency score. It also adds per-user preferences and a shared hard CBF layer, left out of this compact view.}
\label{tab:positioning}
\end{table}

\begin{table}[t]
\centering
\setlength{\tabcolsep}{3pt}
\begin{tabular}{lll}
\toprule
Component & Prior (static) & New in TRRA \\
\midrule
Reliab.\ score & teacher softmax & human, multimodal \\
Gate / region & static $R_\delta$ & online ACI thresh. \\
Spectral align.\ & one teacher & signed multi-party \\
Policy & distilled student & gated-residual ctrl \\
Safety & none & independent CBF \\
Evidence & static data & sim, corpora, study \\
\bottomrule
\end{tabular}
\caption{Inherited versus new contributions relative to the static predecessor. The embodied setting adds multimodal online calibration, sign-consistent pluralism, a valid control policy, an independent safety layer, and human-subjects evidence.}
\label{tab:lineage}
\end{table}

\section{Discussion and Limitations}
We make one contribution central and precise, per-state conformal reliability gating joined to a shared safety layer and a spectral pluralism step that enters the objective, and we keep the rest narrow. The stability result is convergence to an approximate stationary point, not monotone descent. The manipulation boundary is a design principle with an audit, not a proof. Closed-loop plant stability and a formal conditional-coverage guarantee are future work.

Three limitations are load-bearing. Conformal exchangeability is harder to defend here than in the static setting, and online adaptation reduces but does not remove drift. The consensus step can still privilege the majority if $\rho^\star$ is too low, so worst-user reporting is a standing requirement. The input-reliability score certifies consistency, not intent, and safety rests entirely on the CBF layer under the assumptions of Sec.~4.

\section{Conclusion}
An agent that learns from a person needs a principled place to act on guidance and a principled place to stop and ask. TRRA provides both with a correctly scoped conformal gate that is zero on the frontier, a safety layer independent of the learned policy, a spectral step that makes pluralistic alignment measurable, and oversight bounded by an auditable whitelist. The alignment strategy becomes a certified function of state, each claim pitched at the strength its analysis and experiments support.

\section*{Acknowledgments}
We thank the study participants and the volunteer red-team evaluators.

{\fontsize{8pt}{8.8pt}\selectfont
\setlength{\bibsep}{0pt plus 0.3ex}
\bibliography{main}
}

\end{document}